\PassOptionsToPackage{table,dvipsnames}{xcolor}
\PassOptionsToPackage{varqu,varl}{inconsolata}
\documentclass[letterpaper]{article} 
\usepackage{aaai2027}  
\usepackage[hyphens]{url}  
\usepackage{graphicx} 
\usepackage{natbib}  
\usepackage{caption} 
\usepackage{latexsym}
\usepackage{booktabs}
\usepackage{multirow}
\usepackage[utf8]{inputenc}
\usepackage{amsmath}
\usepackage{amssymb}
\usepackage{xcolor}
\usepackage{inconsolata}
\usepackage{pifont}
\usepackage{xspace}
\usepackage{makecell}
\usepackage{array}

\definecolor{commonsense_green}{HTML}{F2F8EE}   
\definecolor{mathematical_blue}{HTML}{F5F8FD}   
\definecolor{numerical_orange}{HTML}{FDF1E9}    
\definecolor{logical_purple}{HTML}{F2F2FC}      
\definecolor{concept_mixing_red}{HTML}{FEECE7}  
\definecolor{composition_yellow}{HTML}{FFF9E7}  
\definecolor{causal_rose}{HTML}{F5ECEB}         
\definecolor{backred}{RGB}{255,190,190}
\definecolor{backblue}{RGB}{210,230,250}
\definecolor{BlueGreen}{RGB}{6,180,185}
\definecolor{RedOrange}{RGB}{240,98,51}
\definecolor{pblue}{RGB}{51,102,204}
\definecolor{pgreen}{RGB}{34,139,34}

\DeclareRobustCommand{\benchmark}{{\fontfamily{zi4}\selectfont  {\textbf{VisHop}}}\xspace}

\definecolor{ppink}{RGB}{230, 150, 170}
\definecolor{catpink}{RGB}{248,239,239}
\definecolor{catpurple}{RGB}{244,240,249}
\definecolor{catyellow}{RGB}{250,247,234}
\definecolor{catblue}{RGB}{239,246,250}

\DeclareRobustCommand{\method}{{\fontfamily{zi4}\selectfont  {\textbf{EvoCanvas}}}\xspace}

\definecolor{ForestGreen}{RGB}{34,139,34}
\definecolor{myyellow}{RGB}{181, 181, 27}

\newcommand{\modelname}[1]{{\fontfamily{pcr}\selectfont {#1}}\xspace}

\title{Render, Retrieve, Refine: Test-Time Evolution for Structured Visual Generation}

\author{
    Kaijie Chen\textsuperscript{\rm 1}\corresponding,
    Chengxiao Dai\textsuperscript{\rm 2},
    Huiyi Chen\textsuperscript{\rm 3},
    Dehai Min\textsuperscript{\rm 3},
    Haoqing Li\textsuperscript{\rm 4},
    Xuanbo Su\textsuperscript{\rm 5},
    Zhihao Dou\textsuperscript{\rm 6},
    Junli Wang\textsuperscript{\rm 7}
}
\affiliations{
    \textsuperscript{\rm 1}University of Virginia, Charlottesville\\
    \textsuperscript{\rm 2}University of Sydney\\
    \textsuperscript{\rm 3}University of Illinois at Chicago\\
    \textsuperscript{\rm 4}University of Science and Technology of China\\
    \textsuperscript{\rm 5}Bairong.Inc\\
    \textsuperscript{\rm 6}Duke University\\
    \textsuperscript{\rm 7}Tongji University\\
    jkkjjj715@gmail.com
}

\begin{document}

\maketitle

\begin{abstract}
Generating structured knowledge images, including graphs, charts, and tables in which every node, edge, and axis must be correct, requires hop-level structural grounding that one-shot text-to-image (T2I) models and fixed agentic workflows do not reliably provide.
The agentic setting further asks a system to accumulate reusable experience across test-time episodes and to allocate its multi-round inference budget in proportion to task difficulty, yet existing benchmarks evaluate only one-shot quality, and similarity-only skill retrieval tends to collapse to redundant patterns under long-horizon reuse.
We propose \method{}, a planner--executor framework whose planner dynamically constructs and refines an image-generation workflow from the query, a retrieved reference skill, and verifier feedback, while the executor carries out the resulting generation and editing steps.
At its core, Pareto-aware Reference Skill Retrieval selects non-dominated skills along novelty and utility-induced local competitiveness, and then ranks them by task similarity, which reduces redundant retrieval and retrieval collapse as the skill pool grows across episodes.
To evaluate this setting, we introduce \benchmark{}, which spans three structure types, seven subject domains, and multi-hop difficulty, and we assess systems along four complementary axes: hop-level Accuracy, PickScore, episodic AUC (E-AUC) for test-time improvement, and normalized inference cost (NIC).
Among open-source and agentic baselines, \method{} reaches the best average Accuracy of $0.59$ and E-AUC of $0.61$ on \benchmark{} while sitting on the cost--performance Pareto front.\nocite{li2026teacher, chen2026false, wang2026very, xu2024reinvent}
\end{abstract}

\begin{figure*}[htbp]
\centering

\includegraphics[width=\linewidth]{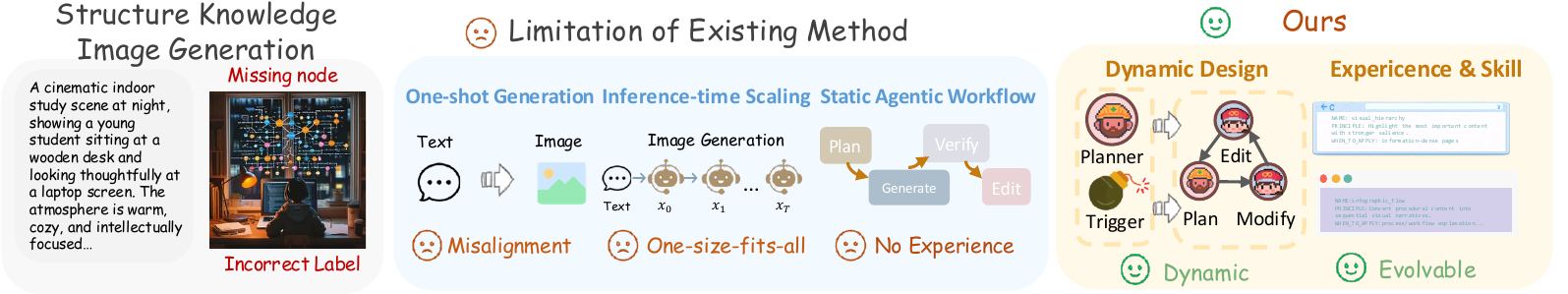}
 
\caption{Motivation of \method{}. }
\label{fig:motivation}
 
\end{figure*}

\section{Introduction}
\label{sec:intro}
Text-to-image (T2I) generation has become a central tool for visual content creation, with applications that span digital marketing, media production, and presentation design. Recent agentic T2I systems~\cite{tian2026unigen} address this regime by composing planning, verification, generation, and editing into multi-round pipelines, which raises a sharper question that single-shot T2I cannot answer: \emph{can an agentic T2I system accumulate reusable experience across test-time episodes and spend its inference budget in proportion to task difficulty?}

\noindent\textbf{Problem setting.}
We formalize \textit{structured knowledge T2I under test-time evolution}.
Given a stream of structured queries $Q_1,\dots,Q_K$, an agent $\mathcal{A}$ produces images $x_k$ at per-episode inference cost $c_k$, and its skill pool is updated after each episode from the execution traces.
The evaluation goal is
\[
\max_{\mathcal{A}}\ \sum_{k=1}^{K} R(x_k;\, Q_k)\quad \text{s.t.}\quad \sum_{k=1}^{K} c_k \le B,
\]
where $R(\cdot)$ scores hop-level structural correctness and visual quality, and $B$ is the total inference budget.
This setting exposes three axes on which existing work is thin: (i) \emph{hop-level correctness} of structural knowledge units, (ii) \emph{cross-episode improvement} through experience reuse, and (iii) \emph{cost-aware} allocation of reasoning, verification, generation, and editing.

\noindent\textbf{Gaps in prior work.}
Three interlocking gaps stand between current systems and this setting.
\textit{(i) Evaluation gap.} Current T2I benchmarks grade one-shot semantic alignment or visual preference, and they do not measure whether each knowledge unit (missing node, mis-connected edge, wrong axis value, swapped cell) is correct, whether an agent improves across episodes, or how that gain is paid for in tokens and image calls.
\textit{(ii) Generation gap.} One-shot T2I models stumble on multi-hop structured constraints, prompt-optimization methods refine a single trajectory but do not accumulate structured experience across episodes~\cite{pourcel2025selfimproving}, and existing agentic pipelines follow fixed templates that overspend on easy queries and underrefine hard ones. \textit{(iii) Retrieval gap.} Existing experience reuse strategies struggle to balance utility, diversity, and efficient long-horizon exploration: similarity-based reuse collapses toward redundant memories~\cite{chen2026avo}, diversity-aware retrieval lacks workflow-level complementarity~\cite{hu2026partition}, exploitation-based reuse suffers from local optima~\cite{su2026helix}, and search-based mechanisms incur high computational cost without persistent reusable memory~\cite{grand2026shoot}.

\noindent\textbf{Our approach.}
We close these gaps with \benchmark{} and \method{}.
\benchmark{} is a structured-knowledge T2I benchmark organized along structure type, subject domain, and reasoning hops, and it is evaluated along four axes: hop-level Accuracy for knowledge-unit correctness, PickScore for visual quality, E-AUC for cross-episode improvement, and NIC for normalized multi-round inference cost.
On the generation side, \method{} is a planner--executor framework. A \textbf{\textit{\ding{168}planner}} dynamically constructs and refines the workflow from the query, a retrieved reference skill, and verifier feedback, and \textbf{\textit{\ding{161}triggers}} online refinement when structural errors or high uncertainty are detected. A lightweight \textbf{executor} then carries out the resulting generation and editing steps, which keeps high-level decisions separate from low-level synthesis.
For cross-episode experience reuse, we introduce \textbf{Pareto-aware Reference Skill Retrieval}: each skill is scored by \emph{novelty}, which suppresses redundancy, and by \emph{utility-induced local competitiveness}, which rewards skills that outperform their semantic neighbors rather than the global pool. The non-dominated set is then extracted, and the final reference skill is chosen by task similarity within that set.
The two-axis Pareto objective directly targets the failure modes that motivate the retrieval gap: novelty prevents the pool from collapsing to a few modes, while local competitiveness prevents high-similarity but low-utility skills from dominating the selection.

\begin{itemize}
    \item[\ding{182}] \textbf{\textit{Problem and benchmark.}} We formalize \textit{structured knowledge T2I under test-time evolution} and construct \benchmark{}, which jointly evaluates \textit{structural correctness, visual quality, cross-episode improvement,} and \textit{inference efficiency} through Accuracy, PickScore, E-AUC, and NIC.

    \item[\ding{183}] \textbf{\textit{Dynamic agentic workflow.}} We propose \method{}, a planner--executor framework that constructs, monitors, and refines the image-generation workflow at inference time, which enables task-adaptive allocation of reasoning, verification, generation, and editing.

    \item[\ding{184}] \textbf{\textit{Pareto-aware skill retrieval.}} We introduce \textbf{Pareto-aware Reference Skill Retrieval}, which combines novelty and utility-induced local competitiveness with task similarity to reduce redundant retrieval and retrieval collapse during long-horizon experience accumulation.

    \item[\ding{185}] \textbf{\textit{Empirical validation.}} On \benchmark{}, \method{} reaches the best average Accuracy ($0.59$) and E-AUC ($0.61$) \emph{among open-source and agentic baselines}, improves Accuracy over \modelname{GEMS} by $24.1\%$ while reducing NIC by $16.1\%$, and surpasses \modelname{Reflexion} on E-AUC by $10.9\%$. Ablations isolate the contributions of dynamic planning and Pareto-aware retrieval.
\end{itemize}

\section{Related Works}
\label{sec:related}

\noindent\textbf{Text-to-image generation.}
One-shot T2I systems have rapidly advanced in semantic alignment and photorealism, ranging from open-source generation models~\cite{cai2025z} to strong closed-source systems~\cite{deepmind2024geminiimage25}. A recent line of work narrows the text--image gap through inference-time scaling~\cite{liao2025imagegen}, agentic image generation~\cite{hahn2025proactive}, and unified visual comprehension and generation~\cite{zhao2024harmonizing}. Recent generative image-editing models also explore masked generative transformers as a unified mechanism for controllable image manipulation~\cite{chow2026masked}. However, these methods still lack the ability to accumulate and reuse successful generation experience over time. We instead formulate structured T2I generation as a multi-episode process with an evolving reusable skill pool.

\begin{figure*}[htbp]
\centering
\includegraphics[width=\linewidth]{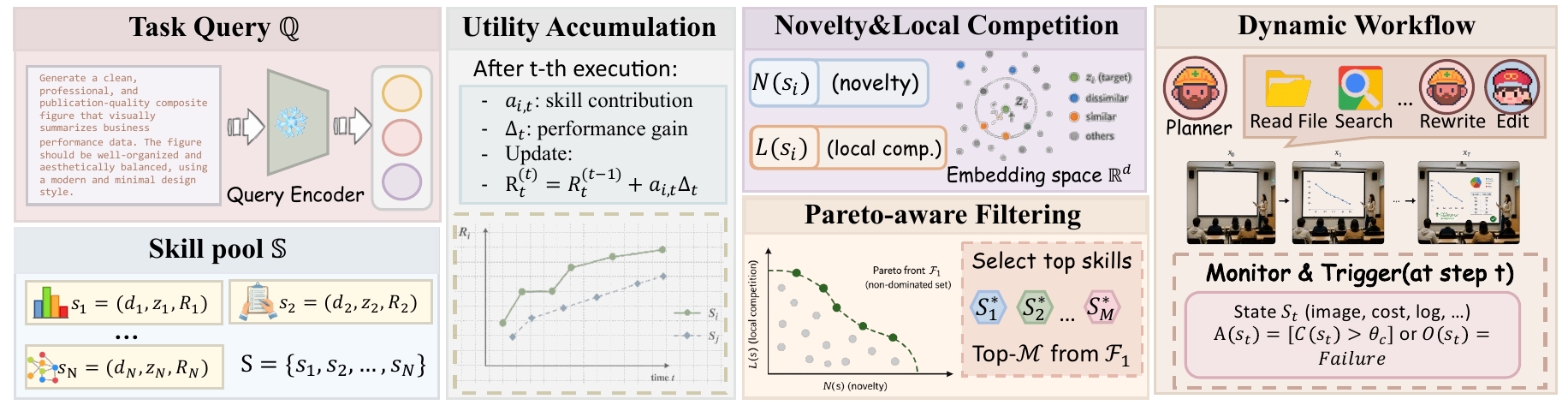}

\caption{Overview of \method{}. At each episode, a reference skill is retrieved from the skill pool by Pareto-aware retrieval, the planner constructs an initial workflow and triggers refinement from verifier feedback, and the executor carries out the resulting generation and editing operations. After the episode, credit-assigned utility updates the pool and the episode trace is distilled into a new skill.}
\label{fig:framework}

\end{figure*}

\noindent\textbf{Text-rich visual understanding and structured generation.}
Large multimodal models unify text localization, recognition, and understanding in document images~\cite{feng2023unidoc} and tables~\cite{zhao2025tabpedia}. These advances provide important perception and reasoning capabilities for structured image tasks, but they primarily optimize a model or system within a single task instance rather than learning reusable generation workflows across episodes.

\noindent\textbf{Agentic generation and memory-based evolution.}
Agentic image systems extend T2I backbones with planning, verification, and editing modules~\cite{feng2026gen}. Most existing systems follow fixed generation templates and do not maintain state across queries~\cite{wang2024genartist}. Memory- and reflection-based agents partially address this limitation by maintaining a growing pool of past trajectories and retrieving relevant experiences~\cite{fang2025comprehensive}. However, existing experience reuse strategies remain limited. Similarity-based reuse collapses toward near-duplicate memories under long-horizon reuse. Diversity-aware evolutionary retrieval models diversity mainly through global embedding distance, which does not necessarily yield workflow-complementary skills~\cite{lin2026can}. Exploitation-based reuse over-reuses elite solutions, leading to novelty collapse and local optima~\cite{xia2026srscientist}. Search-based reuse mechanisms~\cite{zhang2026scinav} improve exploration, but incur high computational cost and lack persistent reusable skill memory. \method{} instead retrieves reusable workflow skills by jointly modeling utility, novelty, and local competitiveness, enabling stable long-horizon experience accumulation beyond similarity-only or utility-only reuse.

\noindent\textbf{Text-to-Image Evaluation Benchmarks.}
Early T2I benchmarks evaluate text--image alignment~\cite{kamath2025geneval} or visual preference~\cite{kirstain2023pickapic}, while reasoning-oriented evaluations extend this to QA-based structural or scientific correctness~\cite{li2026ueval,niu2025wise}. However, existing benchmarks do not evaluate long-horizon experience accumulation or its associated inference cost. \benchmark{} extends existing T2I evaluation by jointly measuring hop-level Accuracy, visual quality, cross-episode improvement, and inference cost across three structure types and seven subject domains. \nocite{lin2024learning,lin2026beyond}

\section{Method}
\label{sec:method}

\method{} instantiates the setting introduced in the Introduction as a per-episode loop with three moving parts: a \emph{Planner--Executor Dynamic Workflow}, \emph{Pareto-aware Reference Skill Retrieval}, and a credit-assignment mechanism that updates skill utility and expands the skill pool. Figure~\ref{fig:framework} illustrates the complete pipeline.

\subsection{Planner--Executor Dynamic Workflow}
\label{sec:construct_workflow}

\noindent\textbf{Action space.}
A workflow is an ordered sequence of operations $\mathcal{W}=(o_1,\dots,o_{|\mathcal{W}|})$ with $o_j\in\mathcal{O}$, drawn from the action space
\[
\mathcal{O}
=
\{\mathsf{rewrite},\ \mathsf{generate},\ \mathsf{edit},\ \mathsf{verify},\ \mathsf{stop...}\}.
\]

\noindent\textbf{Planner policy.}
The planner $\mathcal{A}_\mathsf{plan}$ is a fixed LLM prompted with the query, the retrieved skill, and, when applicable, the current state. Its policy $\pi_\mathsf{plan}$ samples both initial workflows and online revisions:
\[
\begin{aligned}
\mathcal{W}_0
&\sim \pi_\mathsf{plan}(\cdot \mid q, s^\star), \\
\mathcal{W}_{t+1}
&\sim \pi_\mathsf{plan}(\cdot \mid \mathcal{W}_t, \sigma_t).
\end{aligned}
\]
The initial workflow encodes a sub-task decomposition and an operation type for each sub-task. Online revisions cover both local adjustments and global restructuring.

\noindent\textbf{Refinement trigger.}
Instead of refining on a fixed schedule, the planner intervenes only when a problem is flagged. We define the concern score, failure indicator, and refinement trigger as
\[
\begin{aligned}
C(\sigma_t)
&=1-\frac{1}{H}\sum_{h=1}^{H}v_t[h]\in[0,1], \\
F(\sigma_t)
&=\mathbf{1}\{\text{executor error at step }t\}\in\{0,1\}, \\
A(\sigma_t)
&=\mathbf{1}\{C(\sigma_t)>\theta_C \lor F(\sigma_t)=1\}.
\end{aligned}
\]
Refinement fires when $A(\sigma_t)=1$. When refinement fires, the planner resamples $\mathcal{W}_{t+1}$ as described above; otherwise, $\mathcal{W}_{t+1}=\mathcal{W}_t$.

\noindent\textbf{Stopping criterion.}
An episode terminates at the earliest step $t$ that satisfies any of the following conditions: (i) the planner emits $o_{k(t)}=\mathsf{stop}$ (for example, when $C(\sigma_t)=0$), (ii) the operation count reaches the cap $T_{\max}$, or (iii) the accumulated cost would exceed the per-episode budget ceiling $B_k$. The final image $x_k$ is the last $x_t$ produced by the executor.

\subsection{Pareto-aware Reference Skill Retrieval}
\label{sec:skill_retrieval}
\noindent\textbf{Utility update.}
Let $\mathcal{S}_{k-1}=\{s_1,\dots,s_N\}$ enter episode $k$, and let $\mathcal{I}_k\subseteq\{1,\dots,N\}$ index the skills retrieved or cited during the episode; skills outside $\mathcal{I}_k$ receive zero credit. A credit-assignment module $\pi_\mathsf{credit}$, implemented by prompting a fixed LLM with the execution trace $h_{T_k}$ and the indices in $\mathcal{I}_k$, returns simplex weights $\{a_{i,k}\}_{i=1}^{N}$ satisfying $a_{i,k}\ge 0$, $\sum_{i\in\mathcal{I}_k}a_{i,k}=1$, and
$a_{i,k}=0$ for all $i\notin\mathcal{I}_k$.
Skill utilities are updated by
\[
R_i^{(k)}
=
R_i^{(k-1)}+a_{i,k}\Delta_k,
\qquad
\Delta_k=R(x_k;\,q_k),
\]
where $\Delta_k$ is the hop-level accuracy of episode $k$, which keeps the Pareto front aligned with the evaluation objective. We write $R_i\equiv R_i^{(K)}$. After episode $k$, the planner summarizes the trace $h_{T_k}$ into a new skill description $d_{N+1}$ and appends
\[
s_{N+1}
=
\bigl(d_{N+1},\ \phi(d_{N+1}),\ R_{N+1}^{(k)}=0\bigr)
\]
to form $\mathcal{S}_k$.


\noindent\textbf{Novelty and local competitiveness.}
For $s_i\in\mathcal{S}$, let $\mathcal{N}_\kappa(s_i)\subseteq\mathcal{S}\setminus\{s_i\}$ denote its $\kappa$-nearest neighbors under cosine distance $d(\cdot,\cdot)$ on $\phi(\cdot)$ (we write $\kappa$ to avoid a collision with the episode index $k$). We define two maximization objectives:
\[
\begin{aligned}
N(s_i)
&=\frac{1}{\kappa}
\sum_{s_j\in\mathcal{N}_\kappa(s_i)} d(z_i,z_j), \\
L(s_i)
&=\frac{1}{\kappa}
\sum_{s_j\in\mathcal{N}_\kappa(s_i)} \max(R_i-R_j,0).
\end{aligned}
\]
Here, $N(s_i)$ is large when $s_i$ is embedding-distant from its neighbors, which penalizes redundancy, while $L(s_i)$ is large when $s_i$ accumulates more utility than its \emph{local} neighbors.

\noindent\textbf{Pareto filtering.}
We retain only non-dominated skills under the two objectives $(N,L)$. Specifically, $s_j$ dominates $s_i$, written $s_j\succ s_i$, iff $N(s_j)\ge N(s_i)$ and $L(s_j)\ge L(s_i)$ with at least one strict inequality. The resulting Pareto set is
\[
\mathcal{F}_1
=
\{\,s_i\in\mathcal{S}
\mid
\nexists\, s_j\in\mathcal{S}\ \text{s.t.}\ s_j\succ s_i\,\}.
\]
Given a query $q$ with embedding $z_q=\phi(q)$, retrieval is then performed only within $\mathcal{F}_1$:
\[
s^\star
=
\arg\max_{s_i\in\mathcal{F}_1}
\mathrm{sim}(z_q,z_i),
\]
where $\mathrm{sim}(\cdot,\cdot)$ denotes cosine similarity.

\begin{figure}[t]
\centering
\includegraphics[width= 0.7\columnwidth]{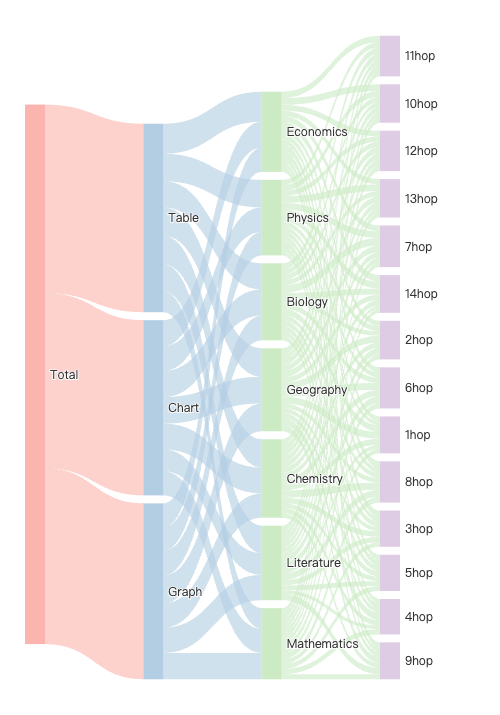}
 
\caption{Distribution of \benchmark{} across structures, subjects, and hop counts.}
\label{fig:distribution}
\end{figure}

\section{\benchmark}
\label{sec:benchmark}

\subsection{Benchmark Construction}

\noindent\textbf{Data collection.}
A team of five human experts reviews prior work on structured visual generation~\cite{peng2025bizgen, sun2026pp, zeng2026slidetailor, chen2026postercraft, feng2026a, li2025science, luo2025mmmg} and identifies three recurring structure formats: \textbf{\textit{graphs}}, \textbf{\textit{charts}}, and \textbf{\textit{tables}}. The benchmark further covers seven subject domains: \textbf{\textit{mathematics}}, \textbf{\textit{geography}}, \textbf{\textit{physics}}, \textbf{\textit{literature}}, \textbf{\textit{biography}}, \textbf{\textit{chemistry}}, and \textbf{\textit{economics}}. The resulting benchmark contains $3{,}218$ instances, whose distributions across structure formats, subject domains, and hop counts are shown in Figure~\ref{fig:distribution}.

\noindent\textbf{Task taxonomy and hop-based design.}
Each sample is formulated as a multi-hop structured image generation task, where each hop denotes an independently verifiable structural constraint~\cite{kabra2026learning}. For graphs, hops specify entities and relations such as nodes, directed edges, hierarchies, and label correspondences. For charts, they capture axis values, legend mappings, trends, numerical comparisons, category orderings, and temporal transitions. For tables, they describe cells, row--column correspondences, entity--attribute mappings, numerical entries, category assignments, and hierarchical organizations. Samples contain between $1$ and $14$ hops, ranging from a single structural requirement to compositions involving multiple entities and interdependent relations. This design enables fine-grained evaluation of whether each required structural unit is rendered correctly, rather than relying solely on the overall visual appearance of the generated image.

\providecommand{\best}[1]{\textbf{#1}}
\providecommand{\second}[1]{\underline{#1}}

\providecommand{\best}[1]{\textbf{#1}}
\providecommand{\second}[1]{\underline{#1}}

\providecommand{\best}[1]{\textbf{#1}}
\providecommand{\second}[1]{\underline{#1}}

\begin{table*}[t!]
\centering
{\small
\setlength{\tabcolsep}{2.0pt}
\renewcommand\arraystretch{1.25}
\begin{tabular}{ll|cc|cc|cc|cc|cc|cc}
\toprule

\multirow{2}{*}{\makecell*[l]{Category}}
& \multirow{2}{*}{\makecell*[l]{Model}}
& \multicolumn{2}{c}{Graph}
& \multicolumn{2}{c}{Chart}
& \multicolumn{2}{c}{Table}
& \multicolumn{2}{c}{Mathematics}
& \multicolumn{2}{c}{Geography}
& \multicolumn{2}{c}{Avg} \\

\cmidrule(lr){3-4}
\cmidrule(lr){5-6}
\cmidrule(lr){7-8}
\cmidrule(lr){9-10}
\cmidrule(lr){11-12}
\cmidrule(lr){13-14}

&
& Acc.$\uparrow$ & PickS.$\uparrow$
& Acc.$\uparrow$ & PickS.$\uparrow$
& Acc.$\uparrow$ & PickS.$\uparrow$
& Acc.$\uparrow$ & PickS.$\uparrow$
& Acc.$\uparrow$ & PickS.$\uparrow$
& Acc.$\uparrow$ & PickS.$\uparrow$ \\

\midrule

\cellcolor{catpink}
& \cellcolor{catpink}\modelname{Nano-Banana}
& \best{0.6620} & \second{0.8433}
& \second{0.5959} & \second{0.8772}
& \best{0.6298} & \best{0.8011}
& \best{0.5927} & \best{0.8124}
& \second{0.6483} & \second{0.8910}
& \best{0.6292} & \best{0.8405} \\

\cellcolor{catpink}
& \cellcolor{catpink}\modelname{GPT-Image-1}
& 0.6027 & \best{0.8540}
& \best{0.6366} & \best{0.8879}
& 0.5705 & \second{0.7918}
& \second{0.5531} & 0.7708
& \best{0.6572} & \best{0.7205}
& \second{0.6033} & \best{0.8446} \\

\cellcolor{catpink}
\multirow{-3}{*}{\makecell[l]{Closed-Source\\Models}}
& \cellcolor{catpink}\modelname{Seedream-4}
& \second{0.6157} & 0.8370
& 0.5496 & 0.8109
& \second{0.5735} & 0.7848
& 0.5346 & \second{0.7950}
& 0.5789 & 0.8658
& 0.5796 & \second{0.8109} \\

\midrule

\cellcolor{catpurple}
& \cellcolor{catpurple}\modelname{Bagel}
& 0.1814 & 0.6127
& 0.1353 & 0.6666
& 0.1592 & 0.5805
& 0.1148 & 0.4648
& 0.1872 & 0.7974
& 0.1586 & 0.6199 \\

\cellcolor{catpurple}
& \cellcolor{catpurple}\modelname{Z-Image}
& \second{0.3648} & \second{0.7461}
& \second{0.3187} & \second{0.7100}
& \second{0.3426} & \second{0.7039}
& \second{0.2935} & \second{0.6325}
& \second{0.3871} & \second{0.8465}
& \second{0.3420} & \second{0.7200} \\

\cellcolor{catpurple}
& \cellcolor{catpurple}\modelname{SD-3.5-medium}
& 0.1002 & 0.4335
& 0.1421 & 0.4544
& 0.1210 & 0.4953
& 0.0936 & 0.3432
& 0.1578 & 0.6046
& 0.1211 & 0.4611 \\

\cellcolor{catpurple}
& \cellcolor{catpurple}\modelname{SD-3.5-large}
& 0.1448 & 0.5061
& 0.1621 & 0.4750
& 0.1250 & 0.4889
& 0.1043 & 0.3609
& 0.1675 & 0.6081
& 0.1440 & 0.4900 \\

\cellcolor{catpurple}
& \cellcolor{catpurple}\modelname{FLUX.1-dev}
& 0.2742 & 0.6975
& 0.2021 & 0.6304
& 0.2480 & 0.6613
& 0.1849 & 0.5159
& 0.2864 & 0.8259
& 0.2414 & 0.6631 \\

\cellcolor{catpurple}
\multirow{-6}{*}{\makecell[l]{Open-Source\\Models}}
& \cellcolor{catpurple}\modelname{Qwen-Image}
& \best{0.4766} & \best{0.7979}
& \best{0.4185} & \best{0.8208}
& \best{0.4444} & \best{0.7337}
& \best{0.3928} & \best{0.6946}
& \best{0.4973} & \best{0.8860}
& \best{0.4465} & \best{0.7841} \\

\midrule

\cellcolor{catyellow}
& \cellcolor{catyellow}
  \modelname{Bagel}$_\mathsf{w/ Self\text{-}CoT}$
& 0.2100 & 0.6513
& 0.1619 & 0.6152
& 0.1828 & 0.6281
& 0.1341 & 0.4680
& 0.2276 & 0.8224
& 0.1849 & 0.6315 \\

\cellcolor{catyellow}
& \cellcolor{catyellow}\modelname{T2I-R1}
& 0.1814 & 0.5727
& 0.1421 & 0.5656
& 0.1320 & 0.5255
& 0.1245 & 0.4251
& 0.1968 & 0.7031
& 0.1518 & 0.5546 \\

\cellcolor{catyellow}
& \cellcolor{catyellow}\modelname{ImageGen-CoT}
& 0.2948 & 0.5861
& 0.2537 & 0.5770
& 0.2256 & 0.5129
& 0.2149 & 0.4426
& 0.3263 & 0.6904
& 0.2580 & 0.5587 \\

\cellcolor{catyellow}
& \cellcolor{catyellow}\modelname{Promptist}
& \best{0.5162} & 0.8275
& \best{0.4385} & \second{0.8514}
& \second{0.4504} & 0.7743
& \best{0.4038} & \best{0.7085}
& 0.5271 & \second{0.8343}
& \best{0.4684} & 0.8177 \\

\cellcolor{catyellow}
& \cellcolor{catyellow}\modelname{Search}
& 0.4220 & \second{0.8288}
& 0.3919 & \best{0.8777}
& \best{0.4538} & \best{0.8066}
& \second{0.3542} & \second{0.6820}
& \best{0.5965} & \best{0.8989}
& \second{0.4226} & \best{0.8377} \\

\cellcolor{catyellow}
& \cellcolor{catyellow}\modelname{Maestro}
& \second{0.4474} & \best{0.8355}
& \second{0.3953} & 0.8444
& 0.3792 & \second{0.7973}
& 0.3348 & 0.6559
& \second{0.5573} & \best{0.8589}
& 0.4073 & \second{0.8257} \\

\cellcolor{catyellow}
\multirow{-7}{*}{\makecell[l]{Prompt\\Optimization}}
& \cellcolor{catyellow}
  \modelname{IRG}$_\mathsf{Bagel}$
& 0.2114 & 0.6261
& 0.1619 & 0.6810
& 0.2008 & 0.6139
& 0.1543 & 0.5069
& 0.2368 & 0.8061
& 0.1914 & 0.6403 \\

\midrule

\cellcolor{catblue}
& \cellcolor{catblue}\modelname{CRAFT}
& 0.4548 & \second{0.8475}
& 0.3827 & \second{0.8584}
& 0.4126 & 0.8143
& 0.3642 & 0.6855
& 0.5173 & \second{0.7853}
& 0.4167 & \second{0.8401} \\

\cellcolor{catblue}
& \cellcolor{catblue}\modelname{Mind-Brush}
& \second{0.5082} & 0.8275
& \second{0.4621} & 0.8474
& 0.4760 & 0.7843
& \second{0.4738} & \second{0.7560}
& 0.5476 & 0.8808
& 0.4821 & 0.8197 \\

\cellcolor{catblue}
& \cellcolor{catblue}\modelname{Unify-Agent}
& 0.1300 & 0.6810
& 0.1119 & 0.6229
& 0.1528 & 0.6538
& 0.0947 & 0.4661
& 0.1672 & 0.8747
& 0.1316 & 0.6526 \\

\cellcolor{catblue}
& \cellcolor{catblue}\modelname{T2I-Copilot}
& 0.3034 & 0.7561
& 0.2621 & 0.7170
& 0.3160 & 0.7439
& 0.2453 & 0.5928
& 0.3568 & 0.8842
& 0.2938 & 0.7390 \\

\cellcolor{catblue}
& \cellcolor{catblue}\modelname{GenAgent}
& 0.3948 & 0.8075
& 0.3527 & 0.8384
& 0.3726 & 0.7743
& 0.3152 & 0.6630
& 0.4479 & 0.7578
& 0.3734 & 0.8067 \\

\cellcolor{catblue}
& \cellcolor{catblue}\modelname{GEMS}
& 0.4968 & 0.7839
& 0.4327 & 0.8248
& 0.4726 & 0.8457
& 0.4343 & 0.7200
& 0.5471 & 0.7166
& 0.4674 & 0.8181 \\

\cellcolor{catblue}
& \cellcolor{catblue}\modelname{Gen-Searcher}
& 0.4948 & 0.7939
& 0.4527 & 0.8448
& \second{0.5226} & \best{0.8657}
& 0.3946 & 0.6887
& \second{0.6078} & \best{0.7989}
& \second{0.4900} & \second{0.8348} \\

\cellcolor{catblue}
& \cellcolor{catblue}\modelname{GenArtist}
& 0.1600 & 0.5213
& 0.1819 & 0.5022
& 0.1428 & 0.5031
& 0.1148 & 0.3809
& 0.1873 & 0.6525
& 0.1616 & 0.5089 \\

\cellcolor{catblue}
\multirow{-9}{*}{\makecell[l]{Agentic\\Methods}}
& \cellcolor{catblue}\method{}
& \best{0.6162} & \best{0.8675}
& \best{0.5421} & \best{0.8784}
& \best{0.5820} & \second{0.8523}
& \best{0.6247} & \best{0.8595}
& \best{0.6375} & 0.8833
& \best{0.5801} & \best{0.8661} \\

\bottomrule
\end{tabular}}
\caption{
Main results on \benchmark.
Accuracy is hop-level and PickScore measures visual quality.
Within each category, methods are ranked independently for each
format and metric. We highlight the \best{best} and
\second{second best} results. Ties receive the same formatting.
}
\label{tab:category_result}
\end{table*}

\subsection{Evaluation Metrics}


\noindent\textbf{(i) Accuracy.}
For each query with $H$ required hops, we compute the hop-level score $R(x;q)=\frac{1}{H}\sum_{h=1}^{H}\mathbf{1}\{\text{hop }h\text{ is correct}\}=\frac{\#\,\text{correct hops}}{\#\,\text{total hops}}$. We report Accuracy by averaging $R(x;q)$ over all queries in the evaluation split. Hop correctness is judged by the powerful verifier \modelname{GPT-5.5}, which receives the query, the generated image, and the list of required hops, and returns a binary correctness label for each hop. We further validate the reliability of \modelname{GPT-5.5} judgments through a human--verifier agreement audit.

\noindent\textbf{(ii) PickScore.} We report PickScore~\cite{kirstain2023pickapic} as a measure of overall visual quality.

\noindent\textbf{(iii) Episodic AUC (E-AUC).}
For repeated test-time episodes $\{R(1),\dots,R(K)\}$, we report $\text{E-AUC}=\frac{\sum_{e=1}^{K} R(e)}{K\cdot R_{\max}}$, where $R_{\max}$ is the maximum achievable per-episode score (here $R_{\max}=1$). E-AUC rewards agents that improve quickly across episodes rather than only those with a strong final-episode score, and it is bounded in $[0,1]$. We also plot $R(e)$ against $e$ as a learning curve.

\noindent\textbf{(iv) Normalized Inference Cost (NIC).}
We define a per-episode cost under a unified model
$
\mathrm{Cost}(x)
=
\alpha T_{\mathrm{LLM}}
+\beta T_{\mathrm{VLM}}
+\gamma N_{\mathrm{gen}}
+\delta N_{\mathrm{edit}}
+\eta N_{\mathrm{verify}},
$
where $T_{\mathrm{LLM}}$ and $T_{\mathrm{VLM}}$ are the token counts consumed by language reasoning and visual feedback, and $N_{\mathrm{gen}}$, $N_{\mathrm{edit}}$, and $N_{\mathrm{verify}}$ count image generations, edits, and verifications. NIC is the ratio to the one-shot baseline, $\mathrm{NIC}=\mathrm{Cost}(x)/\mathrm{Cost}_{\text{one-shot}}$, averaged over $10$ independent runs, and lower is better.

\section{Experiments}
\label{sec:experiments}


\subsection{Experimental Setup}
\label{sec:setup_exp}

\noindent\textbf{Baselines.}
We compare four families of baselines.
\ding{110}~\textbf{Closed-source T2I}: \modelname{Nano-Banana}~\cite{deepmind2024geminiimage25}, \modelname{GPT-Image-1}~\cite{openai2024gptimage1}, \modelname{Seedream-4}~\cite{seedream2025seedream}.
\ding{110}~\textbf{Open-source T2I}: \modelname{Bagel}~\cite{deng2025emerging}, \modelname{Z-Image}~\cite{cai2025z}, \modelname{Qwen-Image}~\cite{wu2025qwen}, \modelname{SD-3.5-medium}, \modelname{SD-3.5-large}, \modelname{FLUX.1-dev}.
\ding{110}~\textbf{Prompt optimization}: \modelname{IRG}, \modelname{T2I-R1}~\cite{jiang2025tir}, \modelname{ImageGen-CoT}~\cite{liao2025imagegen}, \modelname{Bagel$_\mathsf{w/ Self\text{-}CoT}$}~\cite{deng2025emerging}, \modelname{Promptist}~\cite{hao2023optimizing}, \modelname{Search}~\cite{ma2025inference}, \modelname{Maestro}~\cite{wan2025maestro}.
\ding{110}~\textbf{Agentic}: \modelname{Mind-Brush}~\cite{he2026mind}, \modelname{GenAgent}~\cite{jiang2026genagent}, \modelname{GEMS}~\cite{he2026gems}, \modelname{CRAFT}~\cite{kovalev2025craft}, \modelname{T2I-Copilot}~\cite{chen2025t2i}, 
\modelname{Unify-Agent}~\cite{chen2026unify}, \modelname{GenArtist}~\cite{wang2024genartist}, \modelname{Gen-Searcher}~\cite{feng2026gen}. For baselines with specified backbones, we follow the original settings. \method{}, \modelname{GEMS}, \modelname{Gen-Searcher}, and \modelname{CRAFT} all use \modelname{Qwen-Image} as the generator, isolating workflow-level differences from backbone effects.

\noindent\textbf{Protocol.}
 The NIC coefficients $(\alpha,\beta,\gamma,\delta,\eta)$ are fixed once and shared across all methods.

\subsection{Main Results}
\label{sec:main_results}

\noindent\textbf{\method{} achieves the best overall structural accuracy and visual quality among agentic and open-source baselines.}
As shown in Table~\ref{tab:category_result}, \method{} consistently attains the strongest performance across all structured formats. On Graph tasks, \method{} reaches the highest Accuracy of $0.61$ and PickScore of $0.86$, outperforming the strongest agentic baseline \modelname{Mind-Brush} by $21.3\%$ in Accuracy. Similar trends hold on Chart and Table generation, where \method{} achieves $0.54$ and $0.58$ Accuracy, respectively, while also maintaining the best or tied-best PickScore across all methods. Averaged across all formats, \method{} achieves the highest overall Accuracy of $0.59$ and PickScore of $0.86$, surpassing \modelname{GEMS} by $24.1\%$ in Accuracy and improving over \modelname{Gen-Searcher} by $18.4\%$. These results suggest that dynamic workflow refinement and Pareto-aware skill retrieval substantially improve multi-hop structural correctness without sacrificing visual quality.

\subsection{Cost--Performance Frontier}
\label{sec:cost}

\begin{figure}[t]
\centering
\includegraphics[width= \columnwidth]
{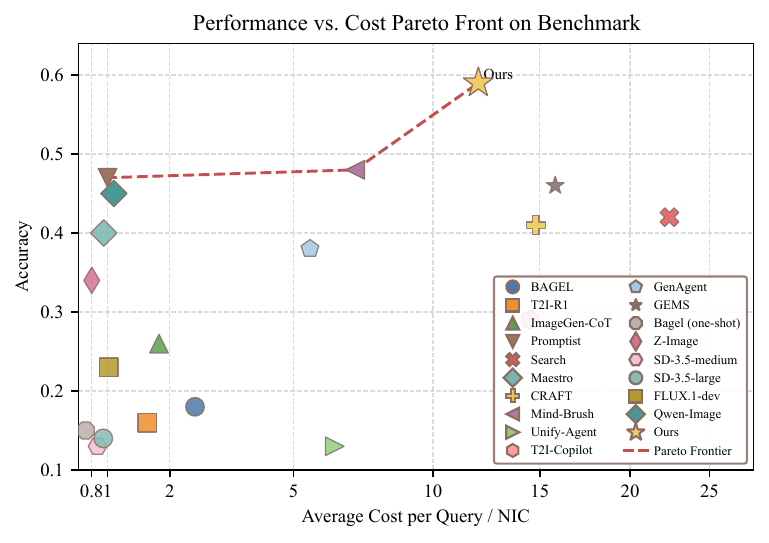}
 
\caption{
Cost--performance trade-off on \benchmark{} ($x$: NIC, lower is better; $y$: average Accuracy, higher is better). \method{} lies on the Pareto frontier.
}

\label{fig:cost}
\end{figure}

\noindent\textbf{\method{} achieves a better cost--performance trade-off than existing baselines.}
Figure~\ref{fig:cost} shows that \method{} lies on the upper envelope of the cost--performance space, achieving an Accuracy of $0.59$ at a cost of $12.0$ NIC. Compared with the strongest baseline, \modelname{Mind-Brush}, \method{} improves Accuracy by $20.3\%$. More importantly, \method{} also outperforms several methods with comparable or even higher costs. Compared with \modelname{GEMS}, \method{} improves Accuracy by $24.1\%$ while reducing NIC by $16.1\%$. Compared with \modelname{CRAFT}, it similarly achieves higher Accuracy with lower cost. Against the expensive \modelname{Search} baseline, \method{} improves Accuracy by $0.17$ while reducing the cost by $40.9\%$. These results suggest that \method{} improves efficiency not by uniformly increasing computation, but by allocating additional inference budget only when refinement is necessary.

\subsection{Difficulty-Aware Inference Allocation}

\begin{table}[htbp]
\centering
{\small
\setlength{\tabcolsep}{2.2pt}

\begin{tabular}{lcccccccc}
\toprule
\multirow{2}{*}{Method}
& \multicolumn{2}{c}{1--2 Hop}
& \multicolumn{2}{c}{3--5 Hop}
& \multicolumn{2}{c}{6--9 Hop}
& \multicolumn{2}{c}{10--14 Hop} \\
\cmidrule(lr){2-3}
\cmidrule(lr){4-5}
\cmidrule(lr){6-7}
\cmidrule(lr){8-9}

& Acc. & NIC
& Acc. & NIC
& Acc. & NIC
& Acc. & NIC \\
\midrule
\rowcolor{gray!10}
\modelname{Qwen-Image}
& 0.64 & 1.00
& 0.53 & 1.00
& 0.44 & 1.00
& 0.34 & 1.00 \\

\modelname{Search}
& 0.62 & 1.36
& 0.50 & 1.68
& 0.41 & 2.07
& 0.29 & 2.51 \\
\rowcolor{gray!10}
\modelname{CRAFT}
& 0.63 & 2.42
& 0.51 & 3.07
& 0.43 & 3.94
& 0.32 & 4.96 \\

\modelname{GEMS}
& 0.67 & 2.26
& 0.56 & 2.88
& 0.45 & 3.67
& 0.34 & 4.51 \\
\rowcolor{gray!10}
\modelname{Gen-Searcher}
& 0.68 & 2.71
& 0.58 & 3.52
& 0.49 & 4.61
& 0.39 & 6.02 \\

\modelname{Mind-Brush}
& 0.66 & 2.18
& 0.56 & 2.47
& 0.47 & 2.86
& 0.38 & 3.11 \\
\rowcolor{gray!10}
\method{}
& 0.73 & 1.62
& 0.67 & 2.31
& 0.59 & 3.08
& 0.49 & 4.06 \\
\bottomrule
\end{tabular}}
\caption{Accuracy and NIC-per-sample under different hop-difficulty levels.}
\label{tab:hop_difficulty}
\end{table}

\noindent\textbf{\method{} allocates inference budget according to task difficulty.}
As shown in Table~\ref{tab:hop_difficulty}, \method{} improves Accuracy over the strongest baseline by $7.4\%$, $15.5\%$, $20.4\%$, and $25.6\%$ as difficulty increases from 1--2 to 10--14 hops. Meanwhile, its per-sample NIC rises by $150.6\%$, indicating that the planner allocates more computation to harder queries and achieves progressively larger gains.

\subsection{Test-time Evolution}
\label{sec:auc}
 



\begin{figure}[t]
\centering
\includegraphics[width=0.85\columnwidth]
{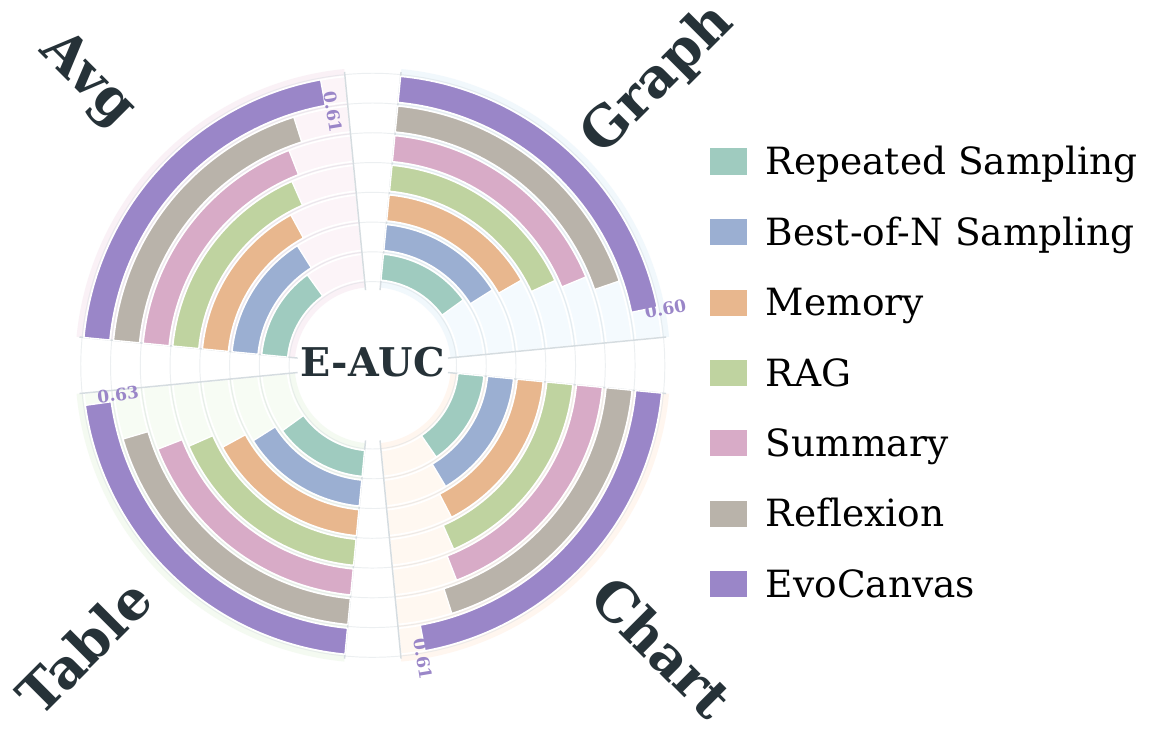}
 
\caption{E-AUC on \benchmark{} across test-time adaptation baselines.
All methods use the \modelname{Qwen-Image} backbone and are evaluated
under the default episode budget $K=200$.}
\label{fig:auc_comparison}
\end{figure}


\begin{figure}[htbp]
\centering
\includegraphics[width= \columnwidth]{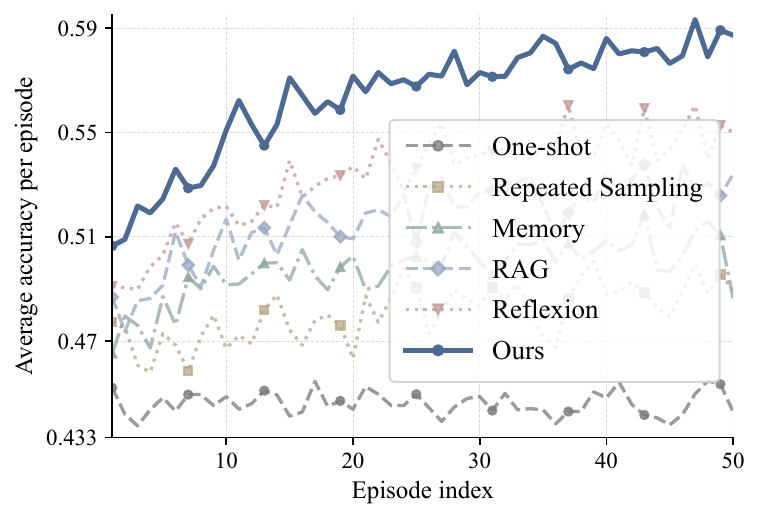}
 
\caption{
Per-episode return $R(e)$ on Average. \method{} stays above all adaptation baselines throughout the episode trajectory.
}
\label{fig:auc_curve_main}
\end{figure}

\begin{figure}[t]
\centering
\includegraphics[width=\columnwidth]{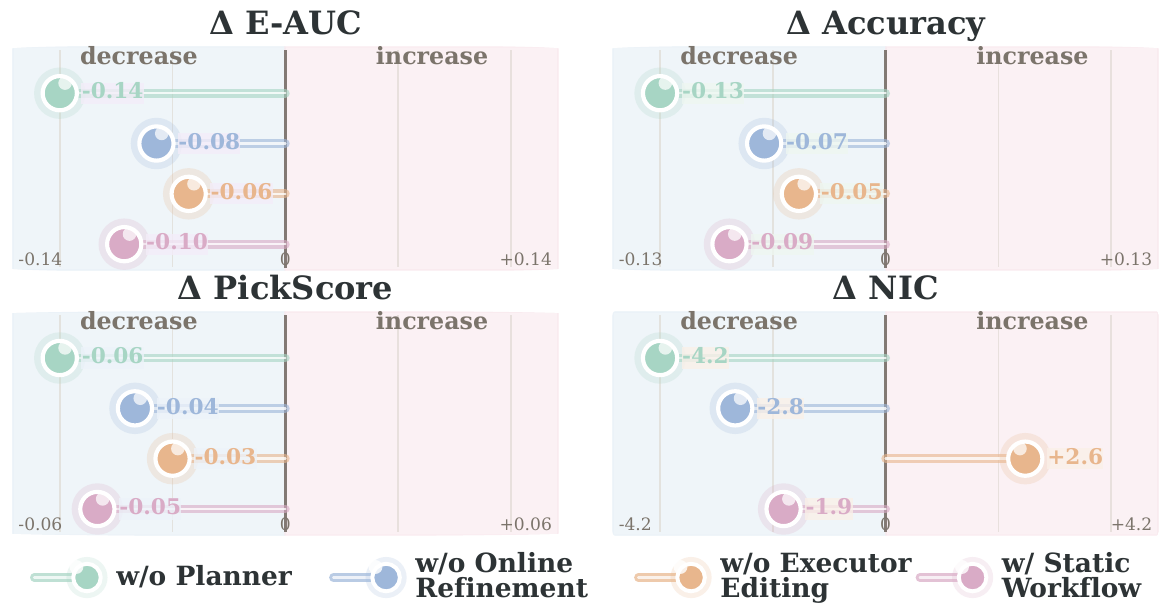}
 
\caption{Workflow ablation results. \textit{w/o Planner} removes the planner entirely, including skill retrieval, task-specific workflow construction, online monitoring, and verifier-triggered refinement. \textit{w/o Online Refinement} keeps the planner's initial workflow construction but disables verifier-triggered re-planning after the first execution.}
\label{fig:auc_curve}
\end{figure}

\begin{figure}[t]
    \centering
    \includegraphics[width=\columnwidth]{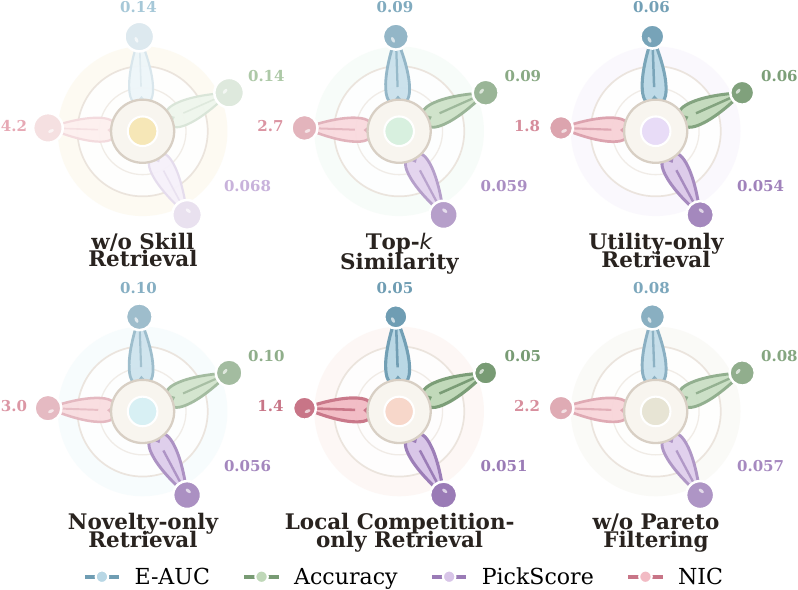}
    \caption{
    Pareto-aware skill retrieval ablation.
    The annotated values show the absolute performance drop relative to the full
    \method{}.
    }
    \label{fig:ab_skill}
\end{figure}

\noindent\textbf{Test-time adaptation consistently improves E-AUC.} Figure~\ref{fig:auc_comparison} compares \method{} against six adaptation strategies on E-AUC. Relative to plain repeated sampling, \modelname{Best-of-$N$} improves average E-AUC by $7.5\%$, while memory-based adaptation achieves a $15.0\%$ gain. Retrieval-augmented adaptation further increases performance to $0.50$, corresponding to a $25.0\%$ improvement over repeated sampling. Language-first reflection provides another substantial gain, with \modelname{Reflexion} reaching $0.55$ average E-AUC, outperforming repeated sampling by $37.5\%$. Under the default $K=200$ evaluation budget, \method{} achieves the best overall performance with $0.61$ average E-AUC, yielding a $52.5\%$ improvement over repeated sampling and a $10.9\%$ gain over \modelname{Reflexion}. Figure~\ref{fig:auc_curve_main} further shows that the performance gaps remain consistent throughout episode trajectory rather than appearing only at the final episode, indicating improvements in both sample efficiency and asymptotic performance.

\subsection{Ablation Study}
\label{sec:ablation}
 
\noindent\textbf{Workflow components.} As shown in Figure~\ref{fig:auc_curve}, removing the planner causes the largest drop, reducing Accuracy by $22.0\%$ and E-AUC by $23.0\%$. Disabling online refinement reduces Accuracy by $11.9\%$ and E-AUC by $13.1\%$, confirming the value of verifier-driven re-planning. The static-workflow variant drops Accuracy by $15.3\%$ and E-AUC by $16.4\%$, showing that workflow dynamism is important. Removing executor editing only reduces Accuracy by $8.5\%$ and E-AUC by $9.8\%$, but increases NIC by $21.7\%$, indicating that editing mainly improves cost efficiency.






\noindent\textbf{Retrieval objective.}
As shown in Figure~\ref{fig:ab_skill}, removing skill retrieval causes the largest drop, reducing E-AUC by $23.0\%$ and Accuracy by $23.7\%$. Top-$k$ similarity retrieval drops E-AUC by $14.8\%$ and Accuracy by $15.3\%$, showing that similarity alone is insufficient. Utility-only and novelty-only retrieval also underperform, reducing E-AUC by $9.8\%$ and $16.4\%$, respectively. Local competition alone is the strongest single-axis variant, but still reduces E-AUC by $8.2\%$ and Accuracy by $8.5\%$. Replacing Pareto filtering with scalarization reduces E-AUC by $13.1\%$ and Accuracy by $13.6\%$, confirming that the non-dominated Pareto structure is critical.

\begin{table}[htbp]
\centering
{\small
\setlength{\tabcolsep}{5.0pt}
\renewcommand{\arraystretch}{1.15}

\begin{tabular}{lccc}
\Xhline{1.1pt}
\rowcolor{CadetBlue!20}
\textbf{Utility Update}
& \textbf{Accuracy $\uparrow$}
& \textbf{E-AUC $\uparrow$}
& \textbf{NIC $\downarrow$} \\
\Xhline{1.1pt}
No Utility Update
& 0.497 & 0.512 & 13.08 \\
\rowcolor{gray!10}
Uniform Credit
& 0.531 & 0.546 & 12.81 \\

Binary Credit
& 0.558 & 0.569 & 12.46 \\
\rowcolor{gray!10}
Success-Only Update
& 0.552 & 0.583 & 12.27 \\
 
\textbf{Graded Credit (Ours)}
& \textbf{0.590}
& \textbf{0.610}
& \textbf{12.00} \\

\bottomrule
\end{tabular}}
\caption{
Ablation of skill-level utility updates. All variants share the planner,
executor, skill pool, and Pareto-aware retrieval; only the utility update differs.
}
\label{tab:credit_ablation}
 
\end{table}

\noindent\textbf{Skill-level utility updates.}
Table~\ref{tab:credit_ablation} varies only the skill-utility update. Without updates, Accuracy and E-AUC fall to $0.497$ and $0.512$ and NIC rises to $13.08$. Uniform credit gains $0.034$ on both metrics but cannot distinguish useful skills from incidental references. Success-only updates trade slightly lower Accuracy than binary credit ($0.552$ vs.\ $0.558$) for higher E-AUC ($0.583$ vs.\ $0.569$), indicating faster and more stable cross-episode accumulation. Graded credit is best, with Accuracy $0.590$ and E-AUC $0.610$ ($5.7\%$ and $4.6\%$ above the strongest simplified variants) and the lowest NIC ($12.00$ vs.\ $12.27$); relative to no updates, it improves Accuracy by $18.7\%$ and E-AUC by $19.1\%$ while reducing inference cost by $8.3\%$.

\section{Conclusion}
We introduce \benchmark{}, a benchmark for structured knowledge-intensive text-to-image generation under test-time evolution, and \method{}, a planner--executor framework that improves through cross-episode experience reuse. \method{} constructs and refines workflows using the query, visual feedback, and difficulty, while Pareto-aware skill retrieval balances utility, novelty, and local competitiveness to reduce redundant reuse. Experiments on \benchmark{} show that \method{} achieves the best hop-level Accuracy and E-AUC among open-source and agentic baselines, while maintaining strong visual quality and competitive inference cost. Results across structure formats and difficulty levels demonstrate the value of adaptive refinement for multi-hop generation.




\bibliography{aaai2027}

\end{document}